\documentclass[11pt,letterpaper]{article}
\newcommand{\AuthorNames}{Fu Xingcheng, Chen Xianjun, Li Zhihao}
\newcommand{\PaperTitle}{Periodic Refresh of Direct Feedback in Dense Neural Networks}
\usepackage[margin=1in,footskip=24pt]{geometry}
\usepackage[T1]{fontenc}
\usepackage{amsmath,newtxtext,newtxmath,microtype}
\usepackage{graphicx,booktabs,caption}
\usepackage[hidelinks,unicode]{hyperref}
\hypersetup{pdftitle={\PaperTitle},pdfauthor={\AuthorNames},pdfkeywords={direct feedback, credit assignment, dense neural networks, training time}}
\renewcommand{\arraystretch}{1.10}
\newcommand{\figwidth}{\linewidth}
\newcommand{\lead}[1]{\par\medskip\noindent\textbf{#1}\enspace\ignorespaces}
\newcommand{\diag}{\operatorname{diag}}
\newcommand{\clip}{\operatorname{clip}}
\newcommand{\fig}[3]{\par\medskip\noindent\begin{minipage}{\linewidth}\centering
  \includegraphics[width=\figwidth]{figures/fig#1.pdf}\par
  \captionof{figure}{#2}\label{#3}\end{minipage}\par\medskip}
\newenvironment{scores}[3]{\par\medskip\noindent\begin{minipage}{\linewidth}\centering\small
  \captionof{table}{#1}\label{#2}\setlength{\tabcolsep}{3pt}
  \begin{tabular*}{\linewidth}{@{\extracolsep{\fill}}#3@{}}\toprule}
  {\bottomrule\end{tabular*}\end{minipage}\par\medskip}
\newcommand{\scor}[2]{\ensuremath{#1\,\pm\,#2}}
\title{\PaperTitle}
\newcommand{\AuthorBlock}[2]{\makebox[0.32\linewidth]{%
  \begin{tabular}[t]{@{}c@{}}\large #1\\[-1pt]
    \small\href{mailto:#2}{\texttt{#2}}\end{tabular}}}
\author{%
  \AuthorBlock{Fu Xingcheng}{fxc@wlhex.com}%
  \AuthorBlock{Chen Xianjun}{xianjun.mx@gmail.com}%
  \AuthorBlock{Li Zhihao}{lizhihao@holdingfuture.com}}
\date{}
\makeatletter
\renewcommand{\maketitle}{\par\begingroup\centering
  {\fontsize{22}{25}\selectfont\bfseries\parbox{0.87\linewidth}{\centering\@title}\par}
  \medskip\noindent\@author\par
  \endgroup\medskip}
\makeatother
\begin{document}
\setlength{\abovedisplayskip}{7pt}
\setlength{\belowdisplayskip}{7pt}
\maketitle
\begin{abstract}
How often should a dense network recompute the map from its output error to each hidden layer? DenseLocalNetwork periodically constructs these maps from the current weights and the mean activation derivatives of a minibatch. Between refreshes, every hidden layer projects the same output residual through its cached map. We separate the errors due to sharing a map across examples, reusing it over time, and normalizing it. For one hidden layer, refreshing an unnormalized map at every step exactly recovers the backpropagation direction for the same loss. A comparison with the Local Pheromone Network separates feedback accuracy from synapse selection. We give an example in which exact feedback still disrupts a previously learned prediction. Across six small single-threaded CPU benchmarks, momentum SGD took 1.10 to 1.62 times as long per step as direct feedback with a 16-step refresh interval. Five configurations had identical leading matrix operation counts for both methods. At approximately equal training time, mean accuracy over three seeds was 95.76\% on downsampled MNIST versus 94.81\% for the best recorded backpropagation variant. The corresponding gap on CIFAR-100 with fixed features was +0.03 percentage points with one hidden layer and -0.35 with three. These results identify a practical trade-off between update frequency and accuracy in small dense models.
\end{abstract}

\section{Introduction}
Which connections should change when a network learns a new association? In the Local Pheromone Network (LPN) of Fu, Chen and Li~\cite{lpn}, each unit selects a small set of synapses using local errors and traces of past activity. DenseLocalNetwork also correlates input activity with a corrective signal. It allows every weight to change. We study how each hidden unit obtains its share of the output error and how often that assignment needs to be recomputed.

Backpropagation (BP) computes that signal for each example by traversing the intervening layers in reverse order~\cite{bp}. With one hidden layer, the map from hidden activations to logits is a single weight matrix. Direct feedback can copy it. With additional nonlinear layers, two examples can require different maps even at identical weights. We cache one map per layer and periodically rebuild it from the weights and mean activation derivatives. Shorter intervals track weight changes more closely at a higher cost. They cannot resolve all differences between examples sharing a map.

\lead{Relation to prior work.}
Feedback alignment transmits errors between layers through fixed random weights~\cite{fa}. Direct feedback alignment projects the output error directly to each hidden layer~\cite{dfa}. We use the latter route. Akrout et al.\ learn feedback connections through perturbations in a weight mirror~\cite{mirror}. Our probe variant measures the response of the entire downstream network to paired perturbations. GrAPE~\cite{grape} fits feedback with forward-mode Jacobian estimates and a cosine objective, interleaving occasional BP updates. Our main variant reads downstream weights at each refresh and constructs the maps explicitly.

\lead{Scope.}
We derive a break-even interval for matrix arithmetic and show why even exact feedback can leave old predictions vulnerable to interference (Section~\ref{sec:lpn}). We then compare complete training procedures at equal epochs and approximately equal training time. Each task fixes features and widths, while optimization, activation and regularization can differ. The benchmarks measure single-task performance.

\newpage
\section{Training from a common output residual}\label{sec:update}
For a batch of $B$ rows let $H_0=X\in\mathbb R^{B\times n_0}$, $W_l\in\mathbb R^{n_l\times n_{l-1}}$ and $n_L=C$. We broadcast each bias across rows. The hidden layers and linear readout compute
\begin{equation}\label{eq:fwd}
 Z_l=H_{l-1}W_l^\top+b_l,\qquad H_l=\phi(Z_l)\quad(l<L),\qquad O=H_{L-1}W_L^\top+b_L .
\end{equation}
Let $G_l=\phi'(Z_l)$ denote the elementwise derivative. The forward pass in Eq.~\eqref{eq:fwd} defines inference. Only training uses the feedback matrices $F_l\in\mathbb R^{C\times n_l}$ in Figure~\ref{fig:arch}.

\fig{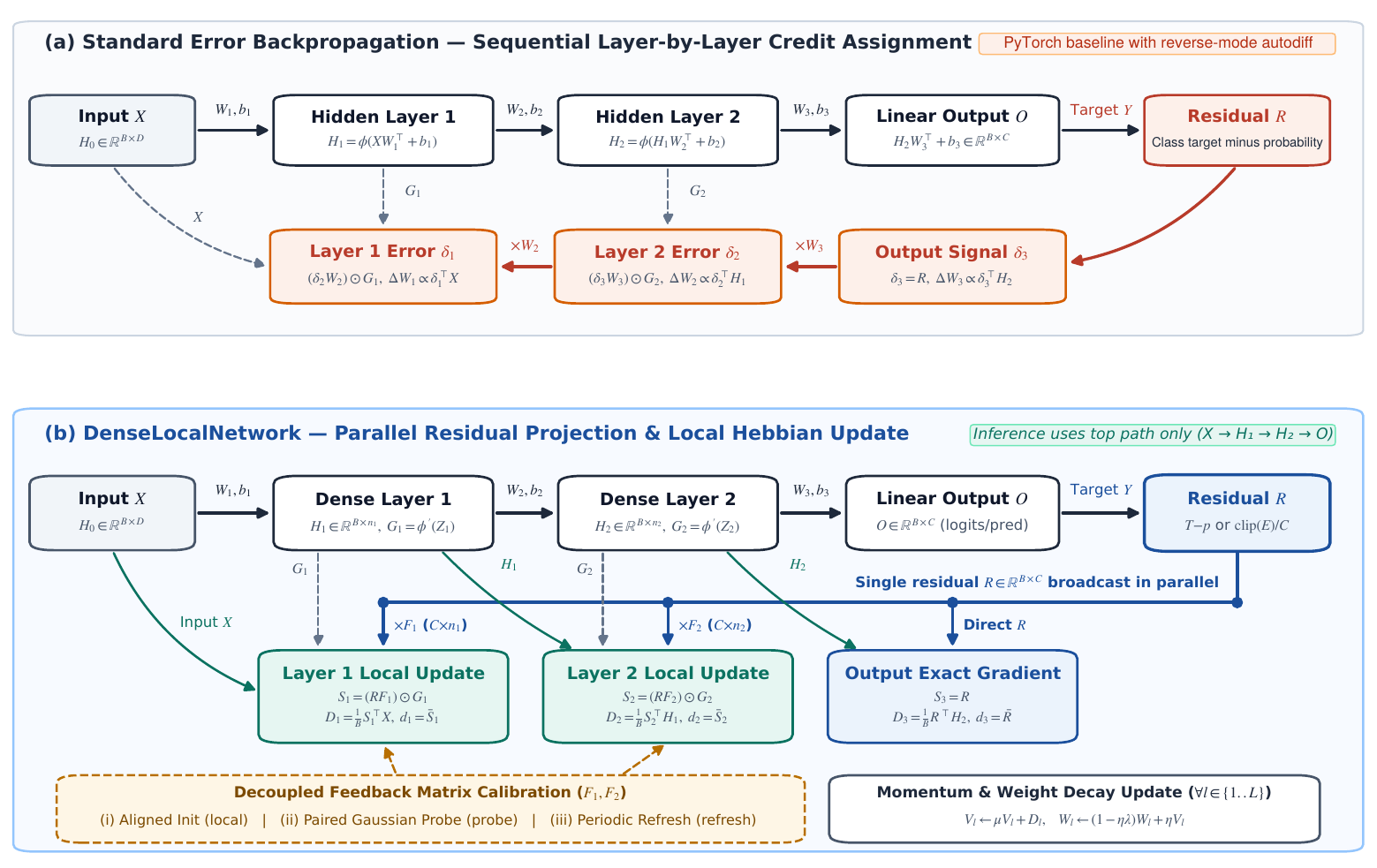}{Credit assignment with the same forward pass. (a) BP propagates errors through successive layers. (b) All updates depend directly on the residual. The implementation loops over layers.}{fig:arch}

\noindent For classification, let $Y$ be one-hot and $T=(1-\epsilon)Y+\epsilon/C$ the smoothed target. For regression, $Y$ contains the real-valued targets. The signed residual and the layer signals are
\begin{equation}\label{eq:res}
 R=\begin{cases}T-\operatorname{softmax}(O) & \text{classification},\\
 \clip(Y-O,-4,4)/C & \text{regression},\end{cases}\qquad
 S_l=\begin{cases}(RF_l)\odot G_l & l<L,\\R & l=L.\end{cases}
\end{equation}
Each layer correlates its input with its signal. With zero initial velocities, learning rate $\eta$, momentum $\mu$ and weight decay $\lambda$, the update is
\begin{equation}\label{eq:update}
\begin{aligned}
 D_l&=S_l^\top H_{l-1}/B, & d_l&=B^{-1}\textstyle\sum_i S_{l,i:},\\
 V_l&\gets\mu V_l+D_l, & v_l&\gets\mu v_l+d_l,\\
 W_l&\gets(1-\eta\lambda)W_l+\eta V_l, & b_l&\gets b_l+\eta v_l .
\end{aligned}
\end{equation}
All directions use pre-update activations. The sign follows from Eq.~\eqref{eq:res}. Given its projected residual, each connection needs only its input and local slope. Labels influence all layers through $R$.

\newpage
\section{Constructing the feedback matrices}\label{sec:feedback}
\lead{Periodic refresh.}
At steps $t=0,K,2K,\ldots$, compute the batch mean $\bar g_l=B^{-1}\sum_i G_{l,i:}$. Starting with $P_{L-1}=W_L$, visit hidden layers in reverse order and set
\begin{equation}\label{eq:refresh}
 F_l=\mathcal N(P_l),\qquad P_{l-1}=P_l\diag(\bar g_l)W_l\quad(l>1).
\end{equation}
Propagate the unscaled $P_l$ and reuse $F_l$ for $K-1$ more steps. Equation~\eqref{eq:res} applies each sample's own slope once. The raw option leaves $P_l$ unchanged. Column normalization divides each column by its Euclidean norm. RMS normalization multiplies the whole matrix by $\sqrt{n_l}/\|P_l\|_F$. Both divisions floor the denominator at $10^{-12}$.

\renewcommand{\figwidth}{0.94\linewidth}
\fig{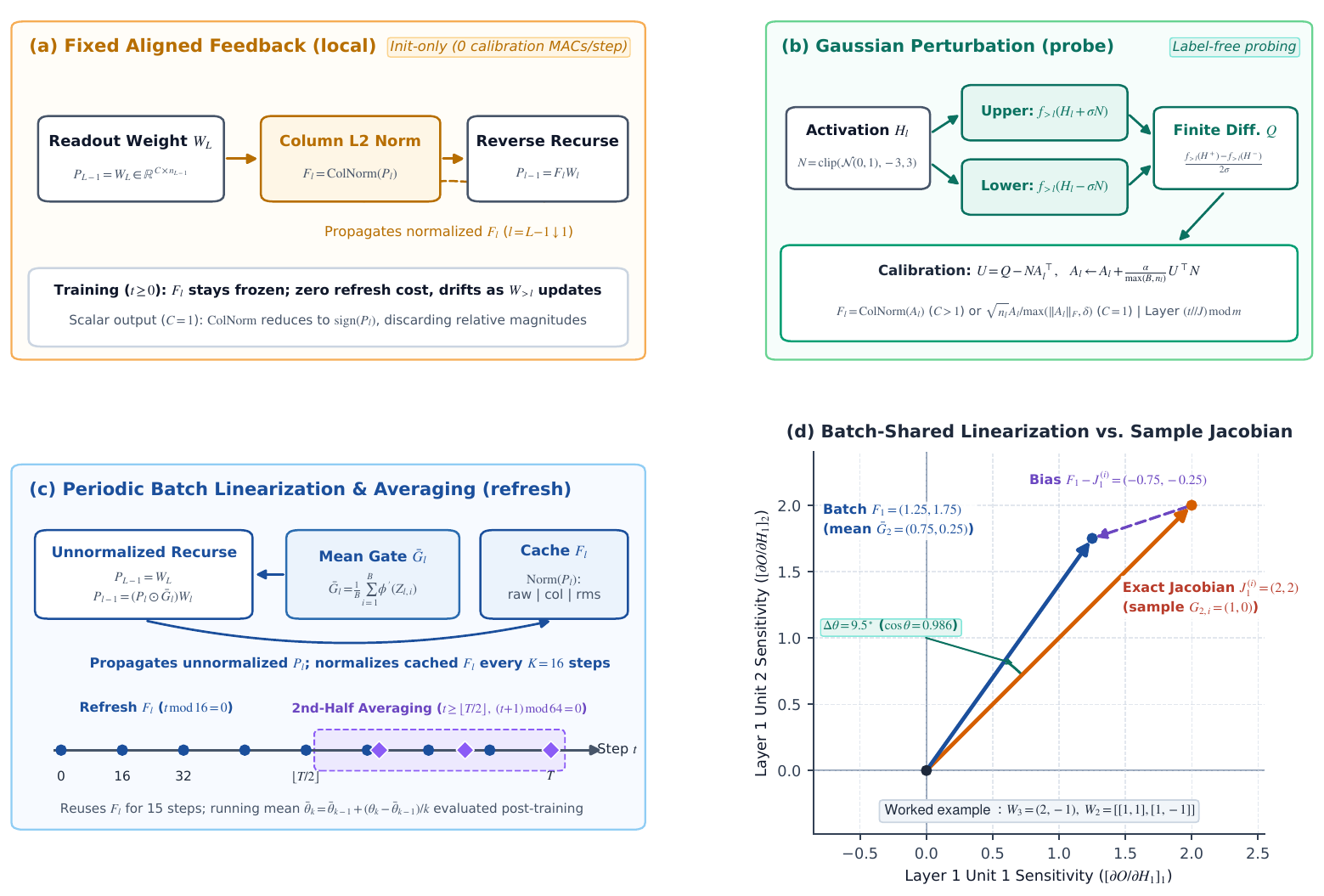}{(a) Fixed initialization. (b) Paired probes. (c) Refresh and averaging schedules. (d) A shared map and a sample Jacobian differ by $9.5^\circ$ in the example of Section~\ref{sec:error}.}{fig:methods}

\renewcommand{\figwidth}{\linewidth}
\lead{Fixed feedback.}
Initialize with $P_{L-1}=W_L$, $F_l=\operatorname{ColNorm}(P_l)$ and $P_{l-1}=F_l W_l$ for $l>1$, then freeze $F_l$. For one output, normalizing each nonzero column effectively retains only its sign.

\lead{Paired probes.}
At a selected layer, draw independent standard normal entries $N$ clipped to $[-3,3]$. For the downstream function $f$, estimate the response and fit a matrix $A_l$ by
\begin{equation}\label{eq:probe}
 Q_l=\frac{f(H_l+\sigma N)-f(H_l-\sigma N)}{2\sigma},\qquad
 A_l\gets A_l+\frac{\alpha}{\max(B,n_l)}(Q_l-NA_l^\top)^\top N .
\end{equation}
Initialize $A_{L-1}=W_L$ and $A_{l-1}=\kappa A_l W_l$, with $\kappa=1$ for tanh and $1/2$ for ReLU or SiLU. Cache the updated estimate with column normalization for $C>1$ and RMS scaling for $C=1$. Rotate probes across layers on designated steps without refresh.

\newpage
\section{Approximation error and computational cost}\label{sec:error}
\lead{The matched loss.}
For cross-entropy with targets $T$, $\partial\mathcal L/\partial O=-R/B$. The same identity holds for regression with $\mathcal L=(BC)^{-1}\sum_{i,c}\rho_4(Y_{ic}-O_{ic})$, where $\rho_4(e)=e^2/2$ for $|e|\le4$ and $4|e|-8$ otherwise. Thus $D_L$ is the exact negative readout gradient in both cases. The regression benchmark evaluates unclipped root mean squared error (RMSE).

\lead{Three sources of error.}
Let $J_{l,t}^{(i)}=\partial O_i/\partial H_{l,i:}$ be example $i$'s $C\times n_l$ downstream Jacobian at step $t$. Write $P_{l,t}$ for the raw matrix that a fresh pass of Eq.~\eqref{eq:refresh} would give on this batch, and $s$ for the most recent refresh. Adding and subtracting these two raw matrices gives
\begin{equation}\label{eq:decomp}
 F_{l,s}-J_{l,t}^{(i)}=
 \underbrace{\mathcal N(P_{l,s})-P_{l,s}}_{\text{normalization}}
 +\underbrace{P_{l,s}-P_{l,t}}_{\text{reuse across steps}}
 +\underbrace{P_{l,t}-J_{l,t}^{(i)}}_{\text{sharing across examples}} .
\end{equation}
The middle term reflects both parameter changes and a change of minibatch. For row $r_i=R_{i:}$, local slopes $g_i=G_{l,i:}$ and input $h_i=H_{l-1,i:}$, substituting the two signals in Eq.~\eqref{eq:update} gives
\begin{equation}\label{eq:bound}
 \|D_l-D_l^{\rm BP}\|_F\le\frac{1}{B}\sum_{i=1}^{B}
 \|h_i\|_2\,\|g_i\|_\infty\,\|r_i\|_2\,\|F_{l,s}-J_{l,t}^{(i)}\|_2 .
\end{equation}
Indeed, each summand in the direction difference is the outer product of $[r_i(F_{l,s}-J_{l,t}^{(i)})]\odot g_i$ with $h_i$. The Frobenius norm of an outer product factors into two vector norms. Applying the triangle inequality and the matrix spectral norm proves Eq.~\eqref{eq:bound}.

\lead{When does a refresh recover BP?}
For one hidden layer, $P_{1,t}=W_{2,t}=J_{1,t}^{(i)}$ for every example. Raw feedback with $K=1$ therefore gives the exact BP directions before momentum and decay. The same argument applies at any depth when each downstream slope vector is constant across the batch. With more than one downstream nonlinearity, the product of mean slopes can even differ from the mean Jacobian because the slopes can covary.

For the two-hidden-layer example in Figure~\ref{fig:methods}(d), take $W_3=(2,-1)$, $W_2=\left[\begin{smallmatrix}1&1\\1&-1\end{smallmatrix}\right]$ and $\bar g_2=(0.75,0.25)$. Equation~\eqref{eq:refresh} gives $P_1=(1.25,1.75)$. An example with $g_2=(1,0)$ has $J_1=(2,2)$. Even at $s=t$, the two vectors differ by $(-0.75,-0.25)$. More frequent refreshes alone cannot eliminate this term.

\lead{Break-even interval.}
Count one dense multiply--accumulate (MAC) per multiply and add. Let $M=\sum_{l=1}^L n_{l-1}n_l$, $A=M-n_0 n_1$, $Q=C\sum_{l=1}^{L-1}n_l$, and $U=\sum_{l=2}^{L-1}n_{l-1}n_l$. Without input gradients, the two full-batch costs averaged over a refresh cycle are
\begin{equation}\label{eq:mac}
 \mathrm{MAC}_{\rm BP}=B(2M+A),\qquad
 \mathrm{MAC}_{\rm direct}=B(2M+Q)+CU/K .
\end{equation}
Forward evaluation and weight directions each cost $BM$. If $A>Q$, direct projection saves MACs precisely when $K>CU/[B(A-Q)]$. If $A\le Q$, no interval gives a strict saving. The count excludes elementwise operations, optimizer work, data movement and dispatch. A probe at layer $l$ instead adds approximately $2B\sum_{j=l+1}^L n_{j-1}n_j+2BCn_l$ MACs on the selected step, accounting for both forward branches and the response fit.

\newpage
\section{Local Pheromone Network and dense feedback}\label{sec:lpn}
Two decisions enter a local update. A learning rule assigns an error to a unit, then determines which of its incoming weights may respond. In LPN, geometry and tags constrain the inputs and pheromone traces modulate their forward contributions~\cite[Sec.~3]{lpn}. In DenseLocalNetwork, changing a cached $F_l$ while holding the weights and biases fixed leaves every prediction in Eq.~\eqref{eq:fwd} unchanged.

\lead{The shared correlation.}
Let $u$ index a receiving unit and $v$ an input. Expanding Eq.~\eqref{eq:update} gives the same type of batch statistic as the synaptic signal in Fu et al.~\cite[Eqs.~11--14]{lpn}. For a valid LPN slot $k$ connected to $v$, the raw signals are
\begin{equation}\label{eq:local}
 q_{uk}^{\rm raw}=\frac{1}{B}\sum_{i=1}^{B} e_{iu}\,\widetilde x_{iuk},\qquad
 (D_l)_{uv}=\frac{1}{B}\sum_{i=1}^{B} (S_l)_{iu}(H_{l-1})_{iv} .
\end{equation}
Here $e$ is LPN's layer error and $\widetilde x$ its gathered input. The statistics agree if the inputs and error signals agree. LPN clips $q^{\rm raw}$ to $q$ and ranks synapses by $|q_{uk}|(0.5+p_{uk})$, where $p$ is the long-term trace. Rising loss can expand the update budget and favor neighbors of recently selected synapses. Falling loss can shrink the budget. The selected increment is $\eta q_{uk} I_{uk}\rho_{uk}$, where $I$ marks selection and $\rho$ scales plasticity. Dense feedback computes every entry of $D_l$. Its signed momentum accumulates directions without ranking synapses (Table~\ref{tab:lpn}).

\begin{scores}{How the two rules use state. The LPN column summarizes Fu et al.~\cite[Secs.~3--4]{lpn}. The dense column describes the periodic variant.}{tab:lpn}{lll}
Decision & Local Pheromone Network & DenseLocalNetwork \\\midrule
Forward inputs & Tag-compatible neighbors with gates & All inputs to each layer \\
Hidden signal & Effective local weights and slopes & Projected residual and local slope \\
Update schedule & Loss changes the budget per unit & $K$ sets steps between map rebuilds \\
Persistent state & Two traces per synapse, optional consolidation & Feedback maps and momentum \\
Protection of prior tasks & Optional partitioning, consolidation or replay & No explicit protection \\
\end{scores}

\lead{Interference with a previous task.}
In the conflict experiment of Fu et al.~\cite[Table~3]{lpn}, task B reverses the targets of task A. With consolidation, the loss on A after B fell from 2.1363 to 0.2036 relative to their baseline, while the loss on B rose from 0.0209 to 2.1273. These measurements concern the sparse model. We use a target reversal to analyze interference in the dense model.

Consider one step with $\mu=\lambda=0$. Let $H_a$ contain the last hidden activations of $n$ old examples. A new batch of $m$ examples has activations $H_b$ and residual $R_b$. Its readout update is $\Delta W_L=\eta R_b^\top H_b/m$ and $\Delta b_L=\eta\mathbf 1_m^\top R_b/m$, where $\mathbf 1_m$ is a column of ones. Expanding Eq.~\eqref{eq:fwd} after all layers update gives the exact change in the old predictions,
\begin{equation}\label{eq:interference}
 \Delta O_a=\underbrace{\frac{\eta}{m}(H_aH_b^\top+\mathbf 1_n\mathbf 1_m^\top)R_b}_{\text{readout weights and bias}}
 +\underbrace{\Delta H_a(W_L+\Delta W_L)^\top}_{\text{change in hidden features}} .
\end{equation}
At a fixed starting state and batch, $K$ can affect only the second term through the hidden updates. With a frozen bias, the all-ones term disappears and orthogonal features cancel the readout contribution.

For a counterexample with trainable biases, take a single scalar regression example with a unit-norm hidden row, $W_L=0$ and $b_L=1$. The old target $+1$ is predicted exactly. Reverse the target to $-1$ on a refresh step. For every $K$, raw feedback is exactly zero, as is the downstream Jacobian. Thus $\Delta H_a=0$, yet $R_b=-2$ changes the prediction by $-4\eta$. The old squared error becomes $16\eta^2$ even with exact hidden credit assignment.

\newpage
\section{Experimental design}\label{sec:design}
\lead{Image tasks.}
MNIST~\cite{mnist} uses the first 10,000 training and 10,000 test examples. Resize each digit to $14\times14$ and flatten it. For CIFAR-100~\cite{cifar}, shuffle the training set with seed 2026 and take 100 images per fine class. All three CIFAR configurations use these same 10,000 training images and the complete 10,000-image test set. CIFAR-20 uses the coarse labels. We denote the shallow and deep fine-label models by C100-1H and C100-3H.

\fig{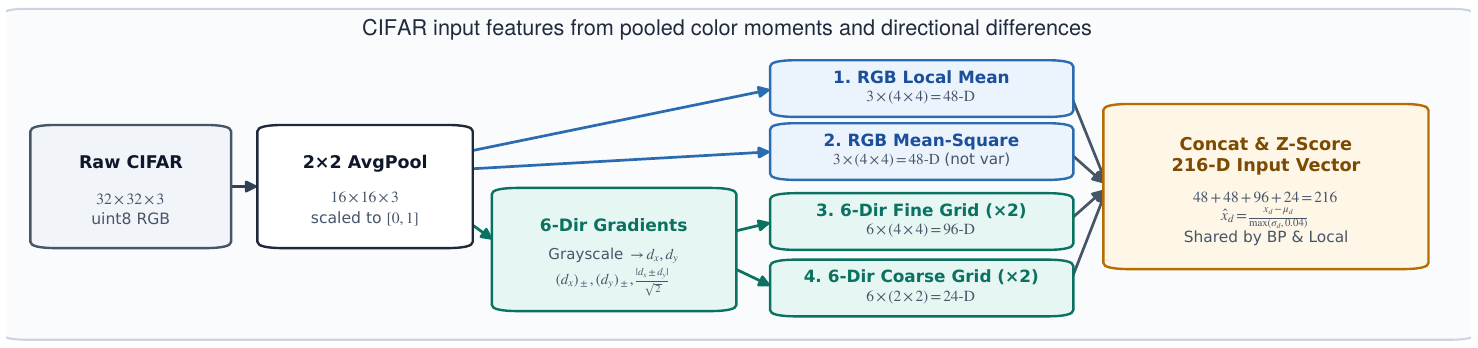}{Both methods receive 216 features. The second RGB block contains mean squares. The directional channels are pooled at two spatial scales.}{fig:features}

\noindent Average-pool each RGB image over $2\times2$ cells and divide by 255. Compute forward differences $d_x,d_y$ of the channel mean, padding the right and bottom edges with zero. With $[a]_+=\max(a,0)$ the six channels in Figure~\ref{fig:features} are
\[
 [d_x]_+,\quad [-d_x]_+,\quad [d_y]_+,\quad [-d_y]_+,\quad |d_x+d_y|/\sqrt{2},\quad |d_x-d_y|/\sqrt{2} .
\]
Concatenate RGB means and mean squares on a $4\times4$ grid, then twice the mean of each directional channel on $4\times4$ and $2\times2$ grids. The blocks contain $48+48+96+24$ entries. Subtract the training mean and divide by the training population standard deviation floored at 0.04 per feature.

\lead{Synthetic tasks.}
Each seed generates 6,656 independent $x\sim\mathcal N(0,I_8)$, of which the first 4,608 train the network and the remaining 2,048 form the test set. The scalar task uses $y_1$ alone. The vector task uses both targets and computes one RMSE over all examples and outputs.
\begin{equation}\label{eq:targets}
 y_1=\sin(1.5x_1)+0.5x_2x_3+0.7[x_4]_+,\qquad
 y_2=\cos(x_5)+x_6x_7-0.3x_8^2 .
\end{equation}

\begin{scores}{Main direct-feedback configurations at both budgets. Each uses $K=16$, momentum 0.85 and parameter averaging. The three hidden layers of C100-3H each have 128 units.}{tab:configs}{lllrcrr}
Task & Widths & Activation & $\eta$ & Scaling & $\lambda$ & $\epsilon$ \\\midrule
MNIST    & $196\to64\to10$ & SiLU & 0.240 & Column & 0 & 0 \\
CIFAR-20 & $216\to64\to20$ & SiLU & 0.045 & RMS & 0.03 & 0 \\
C100-1H  & $216\to128\to100$ & tanh & 0.090 & RMS & 0.01 & 0 \\
C100-3H  & $216\to(128,128,128)\to100$ & tanh & 0.060 & Raw & 0 & 0.15 \\
Scalar   & $8\to64\to1$ & SiLU & 0.060 & Column & 0 & 0 \\
Vector   & $8\to64\to2$ & tanh & 0.090 & Column & 0 & 0 \\
\end{scores}

\lead{Selection and evaluation.}
Each method selects its configuration on a validation split of 1,500 images or 512 synthetic examples using split seed 733. The synthetic validation data also use seed 733. Final training restores the full training split and uses seeds 123, 137 and 251. Image splits stay fixed across seeds. Regression seeds also vary the train and test data. Table~\ref{tab:configs} applies to both budgets.

\newpage
\section{Training time and arithmetic cost}\label{sec:timing}
\lead{Two budgets.}
At equal epochs the image tasks run eight epochs (1,256 updates) and the regression tasks run 20 (1,440 updates). Batches contain 64 examples except for the retained final partial batch. For the time budget, each seed's plain Adam~\cite{adam} run at equal epochs supplies the target duration. The benchmark estimates a step count from each candidate's earlier latency. CPU runs check the clock every eight steps. CUDA runs use the estimated count, so actual times can deviate from the target.

Timing starts after data placement, initialization and batch permutation. It includes indexing, training, refresh and averaging. It excludes feature extraction, validation search, the final copy of averaged weights and testing. CUDA synchronizes at both endpoints. Per-step times are medians across the three run-level means. The totals are medians of the per-run products of steps and mean step time.

\fig{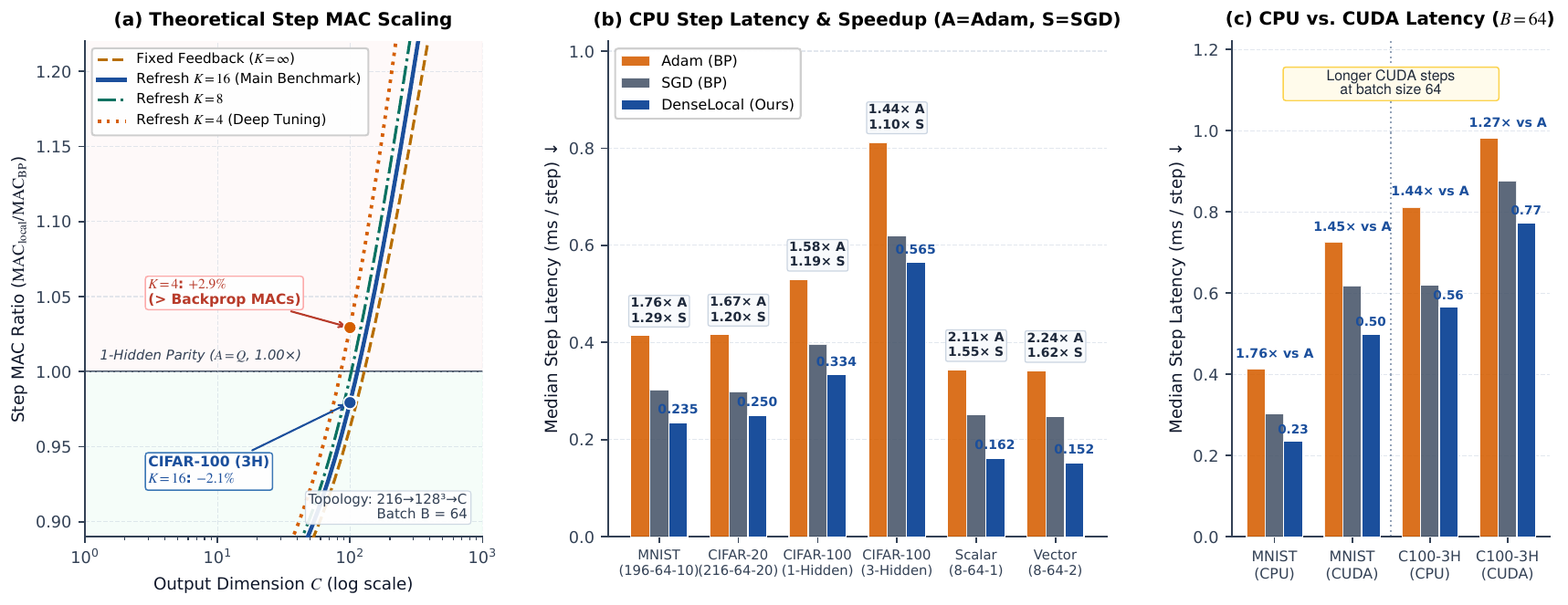}{Arithmetic and measured latency. (a) Equation~\eqref{eq:mac} as the number of outputs varies for three hidden layers of width 128. (b) CPU timings with one PyTorch thread. (c) The two configurations also measured on CUDA. A and S mark ratios relative to plain Adam and momentum SGD.}{fig:time}

\begin{scores}{Median CPU milliseconds per step at equal epochs. Ratios divide baseline latency by direct latency using unrounded values. MACs assume $B=64$ and include amortized refresh.}{tab:time}{lrrrrrr}
Task & SGD & Adam & Direct & SGD/direct & Adam/direct & MACs, BP / direct \\\midrule
MNIST & .302 & .414 & .235 & 1.29 & 1.76 & 1,728,512 / 1,728,512 \\
CIFAR-20 & .299 & .416 & .250 & 1.20 & 1.67 & 2,015,232 / 2,015,232 \\
C100-1H & .396 & .529 & .334 & 1.19 & 1.58 & 5,996,544 / 5,996,544 \\
C100-3H & .619 & .812 & .565 & 1.10 & 1.44 & 12,288,000 / 12,034,048 \\
Scalar & .251 & .343 & .162 & 1.55 & 2.11 & 77,824 / 77,824 \\
Vector & .247 & .341 & .152 & 1.62 & 2.24 & 90,112 / 90,112 \\
\end{scores}

\noindent The five single-hidden-layer models have $A=Q$ and $U=0$. Their timing differences therefore arise outside the MAC count. In C100-3H, $A=45{,}568$, $Q=38{,}400$ and $U=32{,}768$. The threshold in Section~\ref{sec:error} is $K>7.14$. At $K=16$ the saving is 2.1\%. At $K=4$ the cost rises to 12,648,448 MACs per step, 2.9\% above BP. Figure~\ref{fig:time} and Table~\ref{tab:time} show why a faster training loop alone cannot establish a reduction in arithmetic work.

\lead{Implementation.}
CPU updates occur in place. CUDA groups updates after collecting directions. Both store activations and slopes without an autograd tape. C100-3H stores 73,700 parameters, as many velocities and 38,400 feedback entries before averaging. Peak memory and inference latency were not measured.

\newpage
\section{Prediction quality under two budgets}\label{sec:quality}
\renewcommand{\figwidth}{0.96\linewidth}
\fig{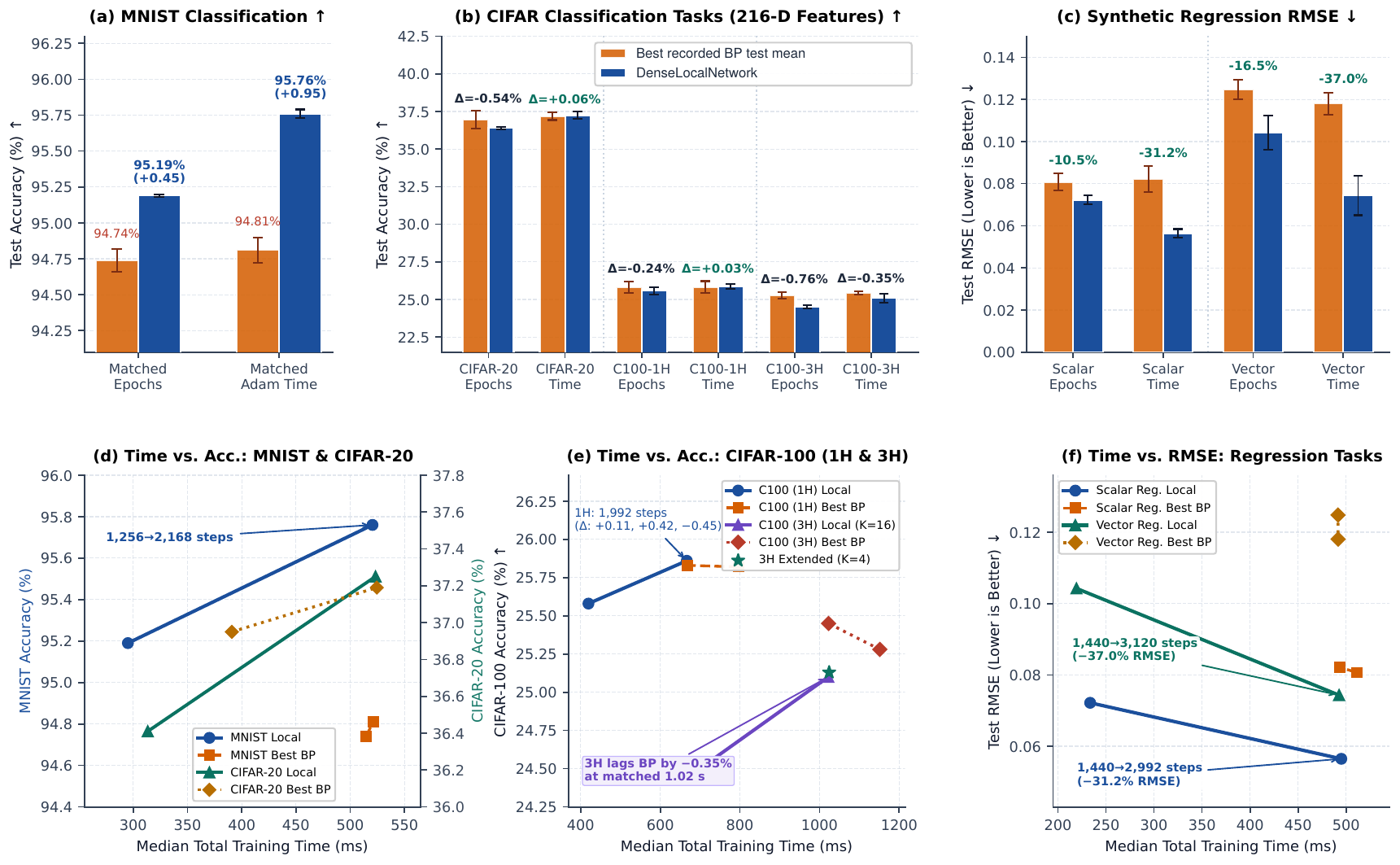}{Test means and sample SDs on CPU (a--c). Lines connect budget endpoints (d--f). Selecting the best BP test mean favors BP and can change the comparator across budgets. The star marks $K=4$.}{fig:budgets}

\renewcommand{\figwidth}{\linewidth}
\renewcommand{\arraystretch}{1.01}
\begin{scores}{Accuracy (\%) or RMSE, three seeds. Median steps and times list direct feedback first. A denotes Adam, S momentum SGD, $+$ averaging and $\ast$ additional regularization.}{tab:quality}{lrrcrr}
Task & Direct & Best BP & BP & Steps & Time (ms) \\\midrule
\multicolumn{6}{@{}l}{\textit{Equal epochs}} \\
MNIST & \scor{95.19}{0.01} & \scor{94.74}{0.08} & A+ & 1256 / 1256 & 295.1 / 514.4 \\
CIFAR-20 & \scor{36.41}{0.08} & \scor{36.95}{0.58} & S+ & 1256 / 1256 & 313.4 / 390.9 \\
C100-1H & \scor{25.58}{0.25} & \scor{25.82}{0.37} & A+$\ast$ & 1256 / 1256 & 419.5 / 797.3 \\
C100-3H & \scor{24.52}{0.12} & \scor{25.28}{0.21} & A+$\ast$ & 1256 / 1256 & 710.0 / 1151.5 \\
Scalar & \scor{0.07218}{0.00213} & \scor{0.08068}{0.00405} & A+ & 1440 / 1440 & 233.6 / 510.9 \\
Vector & \scor{0.10425}{0.00808} & \scor{0.12482}{0.00466} & A & 1440 / 1440 & 219.3 / 491.5 \\\midrule
\multicolumn{6}{@{}l}{\textit{Approximate Adam time}} \\
MNIST & \scor{95.76}{0.03} & \scor{94.81}{0.09} & A+ & 2168 / 1256 & 520.5 / 521.4 \\
CIFAR-20 & \scor{37.25}{0.23} & \scor{37.19}{0.26} & S+ & 2032 / 1736 & 523.3 / 524.5 \\
C100-1H & \scor{25.86}{0.18} & \scor{25.83}{0.39} & A+$\ast$ & 1992 / 1040 & 666.5 / 668.2 \\
C100-3H & \scor{25.10}{0.30} & \scor{25.45}{0.10} & A+$\ast$ & 1800 / 1120 & 1022.0 / 1022.7 \\
Scalar & \scor{0.05648}{0.00194} & \scor{0.08214}{0.00615} & A & 2992 / 1440 & 494.9 / 493.5 \\
Vector & \scor{0.07433}{0.00933} & \scor{0.11807}{0.00521} & S & 3120 / 2040 & 492.6 / 491.6 \\
\end{scores}

\renewcommand{\arraystretch}{1.10}
\noindent At equal epochs, direct feedback leads on MNIST and both synthetic tasks and trails on CIFAR (Figure~\ref{fig:budgets}). Under the time budget, C100-1H gains 736 updates. Its paired gaps against BP are $+0.11,+0.42,-0.45$ percentage points, averaging $+0.027$ points.

\newpage
\section{Sensitivity to feedback and model selection}\label{sec:sensitivity}
\fig{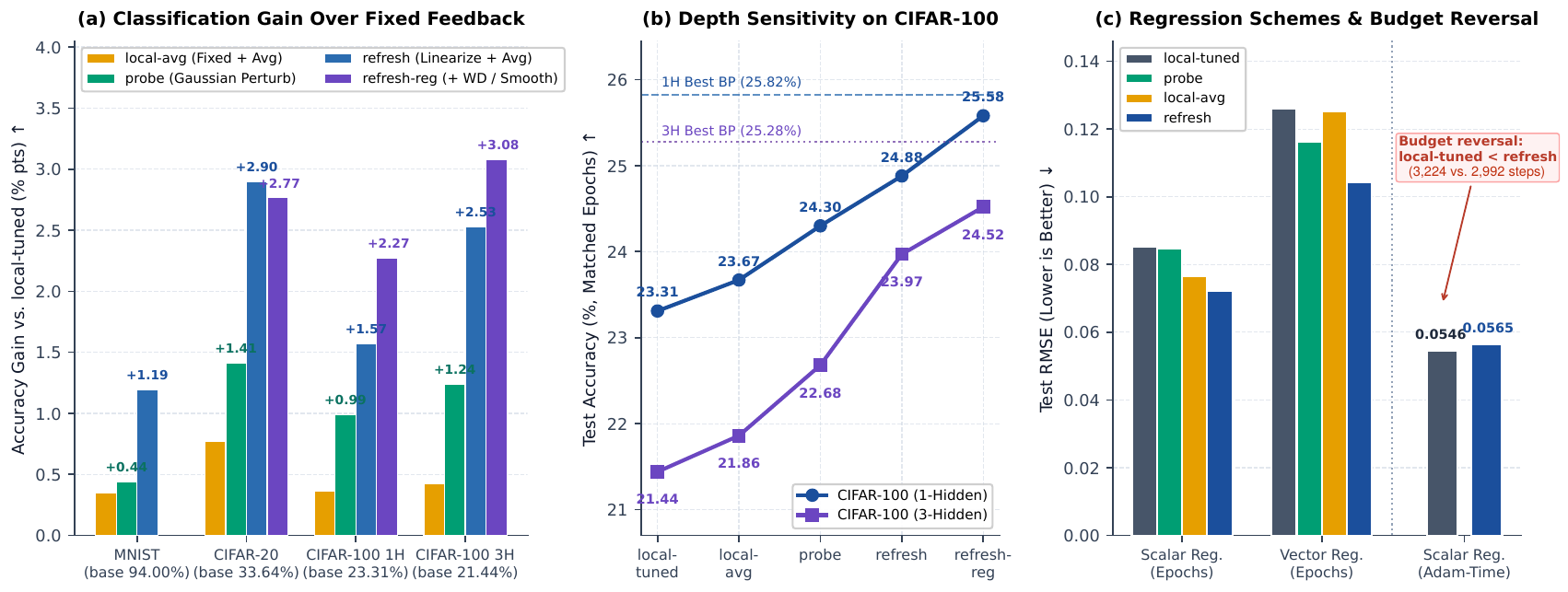}{Feedback variants. (a) Classification gains relative to tuned fixed feedback. (b) Accuracy by depth on CIFAR-100. (c) RMSE at equal epochs and, at right, under a fixed time budget. The methods have separate hyperparameter searches.}{fig:variants}

\lead{Feedback and averaging.}
Probes improve on tuned fixed feedback in all six equal-epoch comparisons. For C100-3H, fixed feedback, probes, refresh with averaging and regularized refresh with averaging give 21.44, 22.68, 23.97 and 24.52\% respectively (Figure~\ref{fig:variants}). Averaging is absent from the probe runs. This comparison cannot isolate the contribution of the refresh alone.

The order changes for scalar regression. At equal epochs the mean RMSE is 0.08523 with fixed feedback and 0.07218 with refresh. At about 495 ms, fixed feedback completes 3,224 steps and attains 0.05457, while refresh completes 2,992 steps and attains 0.05648. The runs use different activations.

\lead{Selection on validation data.}
For each task, we choose the BP variant with the best recorded validation score and use it for both budgets (Table~\ref{tab:val}).

\begin{scores}{Test means for validation-selected BP. The last column gives direct minus this BP variant under the time budget in seed order 123, 137, 251, in percentage points or RMSE.}{tab:val}{lcrrr}
Task & BP by validation & Epochs & Adam time & Paired gaps at Adam time \\\midrule
MNIST    & A & 94.56 & 94.56 & $+1.37,\ +0.98,\ +1.25$ \\
CIFAR-20 & S+$\ast$ & 36.74 & 36.82 & $+0.08,\ +0.26,\ +0.96$ \\
C100-1H  & S+$\ast$ & 25.45 & 25.72 & $+0.13,\ +0.19,\ +0.11$ \\
C100-3H  & A+$\ast$ & 25.28 & 25.45 & $-0.69,\ 0.00,\ -0.36$ \\
Scalar   & A & 0.08214 & 0.08214 & $-0.02370,\ -0.02216,\ -0.03110$ \\
Vector   & A & 0.12482 & 0.12482 & $-0.05435,\ -0.05604,\ -0.04110$ \\
\end{scores}

\noindent Selection changes the C100-1H ordering in Table~\ref{tab:quality}. Direct feedback scores 25.58\%, between validation-selected SGD at 25.45\% and the retrospectively selected Adam variant at 25.82\%. For C100-3H, both rules pick the same BP method. Its time-budget lead remains 0.35 percentage points.

\lead{Refresh interval.}
A separate C100-3H search (validation seeds 137, 719, 973) selected $K=4$. It reached 24.55\% at equal epochs and 25.13\% in 1,024.2 ms, just 0.03 points above $K=16$ after additional tuning.

\newpage
\section{Discussion and conclusions}
Direct feedback took less CPU time per step in all six configurations. Under the time budget it completed more updates and attained lower RMSE on both synthetic tasks. Shallow CIFAR rankings varied with seed and comparator. In C100-3H, refreshing four times as often closed little of the accuracy gap.

Equation~\eqref{eq:decomp} suggests comparing fresh raw feedback with BP at fixed inputs and weights, then measuring reuse and normalization separately. To test retention, one could repeat the partitioned and conflicting tasks of Fu et al.~\cite[Sec.~5.2]{lpn} with matched inputs and masks. Varying $K$ independently of synapse selection and reporting both tasks' losses would distinguish feedback accuracy from protection against interference (Eq.~\eqref{eq:interference}).

\lead{CUDA and applicability.}
CUDA step times for SGD, Adam and direct feedback were 0.618, 0.726 and 0.499 ms on MNIST, and 0.876, 0.981 and 0.773 ms on C100-3H. On the latter, direct feedback and the best recorded BP variant both rounded to 25.02\% at 1,329.1 and 1,314.8 ms against a target of 1,232.7 ms. Two tasks and three seeds cannot establish equivalence or predict performance on other hardware.

\lead{Reproducibility.}
The DenseLocalNetwork report (December 13, 2026) covers 114 CPU and 38 CUDA records plus an interval study. It lists Windows, Python 3.11.14, PyTorch 2.5.1, torchvision 0.20.1, CUDA 12.4 and an RTX 4070 Laptop GPU. CPU model, system load and full validation command were unrecorded.

SGD uses momentum 0.85. BP regression minimizes half the unclipped MSE. The base learning rates are $\{.015,.03,.06\}$ for SGD and $\{.001,.003,.006\}$ for Adam with ReLU, tanh or SiLU. Regularized refresh uses four extra validation epochs. Following the idea of weight averaging~\cite{swa}, averaged runs take the arithmetic mean of post-update parameters at zero-based steps $t\ge\lfloor T/2\rfloor$ with $64\mid(t+1)$, where $T$ is the planned step count. The mean is used only for evaluation. We used OpenAI Codex to draft the manuscript, develop the mathematical analysis, check references, prepare figures, and write scripts to summarize existing experiments.

\end{document}